\documentclass[10pt,twocolumn,letterpaper]{article}

\usepackage[accsupp]{axessibility}  
\usepackage{wacv}              

\usepackage{graphicx}
\usepackage{booktabs}
\usepackage{subcaption}
\usepackage[accsupp]{axessibility}  
\usepackage{multirow}
\usepackage{tikz}
\usepackage{graphicx}
\usepackage[table]{xcolor}
\usepackage{pifont}

\definecolor{wacvblue}{rgb}{0.21,0.49,0.74}
\usepackage[pagebackref,breaklinks,colorlinks,allcolors=wacvblue]{hyperref}  

\def\wacvPaperID{633} 
\def\confName{WACV}
\def\confYear{2027}

\title{FAVOR: Robust Audio--Visual 4D Face Reconstruction Under Occlusion}

\author{
Angeliki Tsinouka$^{1,2}$, George Retsinas$^{1}$,
Petros Maragos$^{1,2}$, Panagiotis P. Filntisis$^{1}$\\[1ex]
$^{1}$HERON -- Hellenic Robotics Center of Excellence, Athena Research Center, Greece\\
$^{2}$National Technical University of Athens, School of Electrical and Computer Engineering, Greece\\
{\tt\small a.tsinouka@athenarc.gr}
}

\begin{document}

\twocolumn[{%
\maketitle
\renewcommand\twocolumn[1][]{#1}

\begin{center}
\vspace{-0.5cm}
    \centering
    \captionsetup{type=figure}

    \includegraphics[width=1\textwidth]{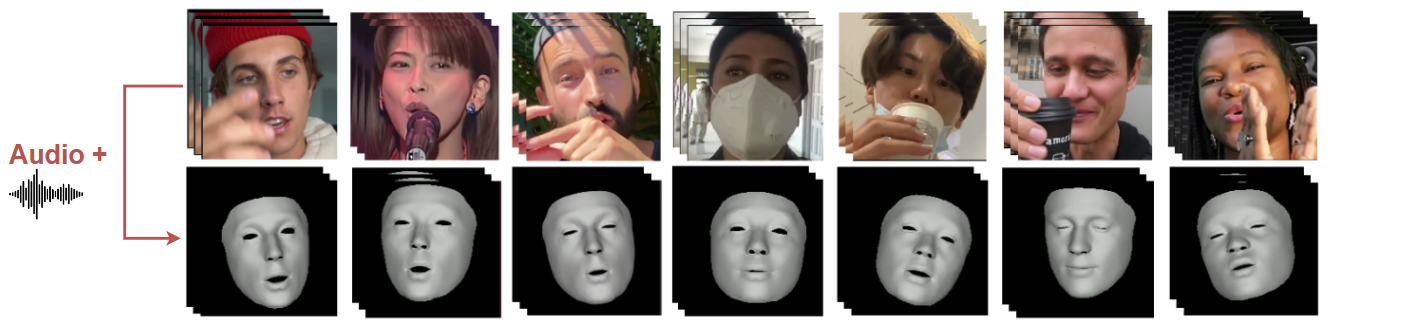}
    \caption{FAVOR reconstructs 3D facial geometry from monocular talking-head videos under real-world occlusions. \textbf{Top:} input frames occluded by hands, microphones, masks, and other objects. \textbf{Bottom:} reconstructions by FAVOR, recovering mouth motion consistent with the spoken audio despite visual obstruction.}
    \label{fig:teaser}

    \label{fig:teaser}

\end{center}
}]

\begin{abstract}

3D face reconstruction from monocular videos remains challenging in real-world scenarios where facial regions are frequently occluded by hands, microphones, or other objects. Vision-only methods degrade under such conditions, while audio-driven approaches capture articulation but lack geometric fidelity. To address these challenges, we propose FAVOR, an audio--visual framework for robust monocular 4D face reconstruction under occlusion. FAVOR integrates cross-modal attention that aggregates nearby acoustic features using visual cues, together with a Soft-DTW loss that reduces sensitivity to small local temporal shifts between predictions and targets. Modality dropout and synthetic occlusion augmentation further improve robustness during training. We also introduce two occlusion-focused benchmarks: FAVOR-bench, which, to the best of our knowledge, is the first benchmark of talking-face videos with real physical occlusions and corresponding per-frame 3D reference meshes, and VOCASET-occl, which augments the VOCASET dataset with realistic synthetic occlusions. Experiments show that FAVOR outperforms state-of-the-art audio--visual and visual-only methods in both 
quantitative metrics and perceptual preference.

\end{abstract}
    
\section{Introduction}

Reconstructing the 3D facial geometry from single monocular images or video is a fundamental task for human-centered applications. Over the past decades, the community has excelled at recovering facial geometry in constrained environments. However, in real-world scenarios such as public talks, interviews, or movie dialogues, the face is routinely covered by hands, microphones, or surgical masks. Such occlusions introduce an additional source of ambiguity, primarily in the mouth region, which is the most dynamically informative part of the face during speech and is critical for human perception. Under these conditions, vision-only methods may produce inaccurate expressions or regress toward less expressive facial configurations.

A natural source of complementary information is the audio signal. Speech contains strong cues about mouth articulation, and prior audio-driven methods have shown that it can effectively animate a face mesh \cite{fan2022faceformer,thambiraja2023imitator,sun2024diffposetalk,chu2025artalk,kim2025deeptalk,danvevcek2023emotional,cudeiro2019capture}. However, audio alone lacks direct visual information about identity, non-verbal expression, and head pose. Visual and acoustic cues are therefore complementary for accurate face reconstruction under occlusion.

Despite the inherently multimodal nature of talking-face reconstruction, limited work has addressed joint audio-visual face reconstruction. Existing AV frameworks primarily fuse modalities through straightforward feature concatenation \cite{hussen2020modality} and may be sensitive to occlusions that cover the whole face \cite{chatziagapi2023avface}. Other efforts target occluded face reconstruction directly \cite{selvaraju2025ofer,li2023robust}, but do not exploit the audio modality. These limitations motivate a reconstruction framework that can effectively combine both modalities when visual observations are incomplete.


In this work, we propose \textbf{FAVOR} (\textbf{F}ace \textbf{A}udio \textbf{V}isual \textbf{O}cclusion robust \textbf{R}econstruction), an audiovisual framework for 4D facial expression reconstruction from monocular talking-head videos. FAVOR employs locality-constrained cross-modal attention, allowing visual features to selectively incorporate relevant acoustic context from a local temporal neighborhood. A contrastive audiovisual objective further encourages consistency between corresponding audio and visual representations. To make temporal supervision less sensitive to small local variations, we complement frame-wise objectives with a Soft Dynamic Time Warping loss. Modality dropout and synthetic occlusion augmentation further improve
training robustness. In particular, modality dropout allows the expression branch to remain reliable when either audio or visual features are missing or degraded.

To evaluate our approach, we introduce two occlusion-focused benchmarks. VOCASET-occl extends the established VOCASET dataset with realistic synthetic occlusions, while FAVOR-bench contains talking-face videos recorded with real physical mouth occlusions and corresponding per-frame 3D reference meshes. Experimental results show that FAVOR outperforms state-of-the-art visual-only and audiovisual approaches in quantitative evaluation and perceptual preference under occlusion.

In summary, our contributions are:
\begin{itemize}
    \item We propose FAVOR, an audio--visual framework for robust 4D face reconstruction from monocular videos under occlusion.
    \item We introduce locality-constrained cross-modal attention, contrastive audio-visual supervision, and Soft-DTW temporal supervision to improve audiovisual fusion and temporal robustness.
    \item We introduce FAVOR-bench, a multiview audiovisual benchmark
    in which speakers perform utterances with real physical mouth
    occlusions. Unlike synthetic overlays, it captures changes in
    articulation caused by the occluding object and provides 3D reference
    geometry from simultaneous unoccluded views. We complement it with
    VOCASET-occl for controlled evaluation under synthetic occlusions and
    show that FAVOR outperforms the evaluated audiovisual and visual-only
    baselines on both benchmarks.
\end{itemize}
Source code, pre-trained models, and our newly introduced benchmarks will be made publicly available.

\section{Related Work}
Prior work on 3D face reconstruction can be broadly divided into vision-only, audio-driven, and more recent audiovisual approaches.

\textbf{Visual-driven methods.} Monocular 3D face reconstruction has been extensively studied using both model-free ~\cite{feng2018joint,jackson2017} and parametric representations ~\cite{blanzvetter1999,cao2013facewarehouse,li2017flame}. Recent learning-based approaches ~\cite{retsinas2024smirk, schoneveld2025sheap, liu2025teaser} commonly employ parametric face models such as FLAME ~\cite{li2017flame} together with differentiable rendering and perceptual supervision to recover facial geometry and expression from images or video. While these methods produce accurate facial geometry, they remain dependent on visible facial evidence and can degrade under severe occlusion.

Recent work has specifically addressed reconstruction from occluded faces. FOCUS ~\cite{li2023robust} jointly trains a face autoencoder with an outlier segmentation network to exclude occluded regions during 3DMM fitting. OFER~\cite{selvaraju2025ofer} and Diverse3DFace~\cite{dey2022diverse}, instead, use generative formulations to obtain multiple plausible reconstructions from incomplete observations. However, these methods rely exclusively on visual cues, do not exploit speech information, and may produce plausible reconstructions that do not necessarily reflect the speaker’s actual geometry. FAVOR bridges this gap by using the audio signal as a guide, ensuring the reconstruction is accurate to the speech.

\textbf{Audio-driven methods.} Audio-driven facial animation predicts facial motion directly from speech. Early works regressed vertex positions or 3DMM parameters from handcrafted MFCC features. VOCA~\cite{cudeiro2019capture} advanced this by learning to disentangle speech-correlated articulations from identity-specific traits on a registered mesh topology. More recently, Transformer-based architectures, such as FaceFormer~\cite{fan2022faceformer}, leverage self-supervised speech representations to capture long-range temporal dependencies. DiffPoseTalk~\cite{sun2024diffposetalk}, ARTalk~\cite{chu2025artalk} and DeepTalk~\cite{kim2025deeptalk} improve motion expressiveness and diversity through generative or autoregressive formulations. Although these methods effectively capture speech articulation, they primarily target animation rather than reconstructing the observed face.


\textbf{Audio-visual methods.} To overcome the limitations of vision-only and audio-only approaches, recent work has begun integrating both modalities for 4D face reconstruction. AVFace~\cite{chatziagapi2023avface} employs a coarse-to-fine pipeline in which audio features serve as a prior to refine facial geometry, Speech4Mesh~\cite{he2023speech4mesh} conditions monocular reconstruction on speech embeddings, and Modality Dropout (MD)~\cite{hussen2020modality} trains a shared encoder with random input masking. However, existing approaches remain sensitive to severe visual occlusions or rely on relatively direct multimodal fusion. FAVOR instead uses locality-constrained cross-modal attention to incorporate relevant acoustic context when visual evidence is incomplete, together with a Soft-DTW loss.
\section{Methodology}

Given a monocular talking-head video and its corresponding audio signal,
our goal is to reconstruct the time-varying 3D facial geometry of the
speaker. We represent facial geometry using the FLAME parametric face
model~\cite{li2017flame} and estimate its parameters through a
\emph{multi-branch encoder}, where dedicated vision-only branches predict
identity and head pose, while a joint audio--visual branch infers
facial expressions from fused acoustic and visual cues.

\subsection{Face Representation}

We represent 3D facial geometry using FLAME~\cite{li2017flame}, 
which generates a mesh of $n_v = 5023$ vertices from identity 
and expression parameters (300 and 100 coefficients respectively). 
The facial shape is controlled by identity coefficients $\beta$, while 
facial motion is captured through expression parameters 
$\psi_{\text{expr}}$, eye-blink blendshapes $\psi_{\text{eye}}$, and 
jaw rotation $\theta_{\text{jaw}}$. Global head transformation is defined 
by rigid pose parameters $\theta_{\text{pose}}$ and orthographic camera 
parameters $c$. 
For brevity, we group these as 
$\psi = \{\psi_{\text{expr}}, \psi_{\text{eye}}, \theta_{\text{jaw}}\}$ 
and $\theta = \{\theta_{\text{pose}}, c\}$.


\begin{figure*}[t]
    \centering
    \includegraphics[width=1.0\textwidth]{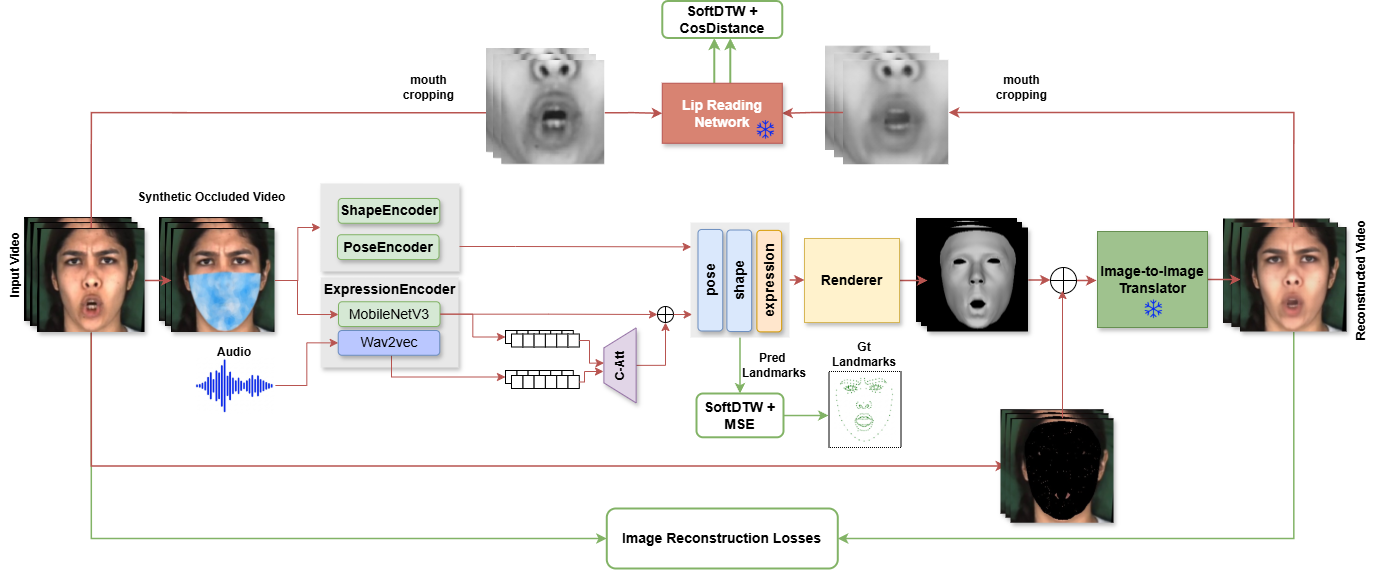}
    \caption{\textbf{Overview of FAVOR.} The input video (synthetically occluded during training) and its audio are processed by a multi-branch encoder. Identity ($\beta$) and pose ($\theta$) are predicted by vision-only branches. Expression parameters ($\psi$) are estimated from fused audio--visual features. All supervision is applied against the original, non-occluded frames.}
    \label{fig:architecture}
\end{figure*}



\subsection{Identity and Pose Estimation}
The identity and pose branches operate exclusively on the visual input.
Following SMIRK~\cite{retsinas2024smirk}, each branch uses a 
MobileNetV3~\cite{howard2019searching} backbone to predict the identity 
shape coefficients $\beta = \mathcal{E}_\beta(I)$ and the global 
transformation parameters $\theta = \mathcal{E}_\theta(I)$.
Because our contribution focuses on expression recovery under mouth occlusion, we retain the visual identity and pose branches of SMIRK and evaluate expression using a controlled identity and alignment protocol.

\subsection{Expression Estimation}

Unlike identity and pose, facial expressions are strongly coupled with 
speech dynamics, particularly in the mouth region, which is both the 
most articulated part of the face and the most frequently occluded. 
The expression encoder $\mathcal{E}_\psi$ therefore integrates both 
visual and audio modalities, extracting modality-specific features 
before fusing them through a cross-modal attention mechanism.

\noindent\textbf{Visual Features.}
The visual stream is processed by a MobileNetV3 backbone that extracts 
frame-level features from an input sequence 
$\mathcal{S} = \{I_0, I_1, \ldots, I_{T-1}\}$:
\begin{equation}
    V = \mathcal{E}_v(\mathcal{S}) \in \mathbb{R}^{T \times C},
\end{equation}
where $T$ is the number of frames and $C$ the feature dimension.

\noindent\textbf{Audio Features.}
Wav2Vec 2.0~\cite{baevski2020wav2vec20frameworkselfsupervised} extracts 
contextualized acoustic features from the raw waveform $w_a$, giving 
$A_o = \mathcal{E}_a(w_a) \in \mathbb{R}^{T_a \times D}$. Since audio 
and video operate at different temporal resolutions ($f_a \approx 50\,$Hz 
vs.\ $f_v = 25\,$fps), a lightweight audio head $\mathcal{H}_a$ — a 
strided 1D convolution followed by four convolutional layers and a linear 
projection — resamples and projects $A_o$ to match the visual resolution: 
$A = \mathcal{H}_a(A_o) \in \mathbb{R}^{T \times C}$.

\noindent\textbf{Cross-Modal Fusion.}
We fuse the two modalities through a locality-constrained cross-modal 
attention mechanism, where $V$ acts as queries and $A$ as keys and 
values. To encourage the model to focus on temporally nearby acoustic information, we introduce a learnable locality bias penalizing attention between 
temporally distant frames:
\begin{equation}
    B(i,j) =
    \begin{cases}
        -\alpha\,\dfrac{d(i,j)^2}{\tau^2}, & d(i,j) \leq \tau, \\[6pt]
        -\infty, & d(i,j) > \tau,
    \end{cases}
\end{equation}
where $d(i,j) = |i-j|$, $\alpha = \operatorname{softplus}(s)$ is a 
learnable scale, and $\tau$ a fixed bandwidth. $B$ is shared across 
all heads and added to the attention logits before softmax:
\begin{equation}
    \hat{A} = \operatorname{softmax}\!\left(\frac{V W_Q (A W_K)^\top}
    {\sqrt{d}} + B\right) A W_V.
\end{equation}
The output is residually combined and normalized, 
$A' = \operatorname{LayerNorm}(A + \hat{A})$, yielding a filtered 
representation retaining speech components consistent with the 
observed visual motion. Finally, $A'$ and $V$ are concatenated and 
passed through temporal convolution blocks $\mathcal{F}$ to produce 
the expression parameters, $\psi = \mathcal{F}([V \,\|\, A'])$.

\subsection{Supervision Objectives}

During training, the input video is synthetically occluded 
(Sec.~\ref{sec:training_strategy}), but all losses are computed against the original, non-occluded frames, forcing the model to recover the true facial motion behind the occlusion.

\noindent\textbf{Contrastive Synchronization Loss.}
Before fusion, we align the visual and acoustic feature spaces 
via an InfoNCE~\cite{oord2018representation} objective, treating 
temporally aligned audio-visual pairs as positives and misaligned 
frames as negatives:
\begin{equation}
    \mathcal{L}_{\text{sync}} = - \frac{1}{T} \sum_{t=1}^{T} 
    \log \frac{\exp(V_t \cdot A_t / \tau_c)}
    {\sum_{j=1}^{T} \exp(V_t \cdot A_j / \tau_c)},
\end{equation}
where $\tau_c$ is a temperature hyperparameter. This pre-alignment 
ensures that attention dot-products reflect semantic correspondence 
rather than modality-specific variance.

\noindent\textbf{Soft-DTW Landmark and Lip-Reading Losses.}
Frame-wise losses such as MSE enforce exact correspondence between predicted and target facial motion. However, finite frame-rate sampling can shift the same movement to neighboring frames, causing large penalties despite correct temporal behavior. To reduce sensitivity to these local shifts, we adopt Soft-DTW~\cite{cuturi2017softdtw} only during training.

We supervise lip motion at two levels. At the geometric level, 
predicted landmarks $\hat{L}$ are aligned to ground-truth $L$ via 
$\mathcal{L}_{\text{lm-soft}} = \operatorname{SoftDTW}_{\gamma}(\hat{L}, L)$.
At the perceptual level, following SPECTRE~\cite{filntisis2023spectre}, 
mouth crops from the rendered reconstruction are passed through a 
pretrained lip-reading network, and the resulting embeddings 
$\epsilon^R$, $\epsilon^I$ are aligned via 
$\mathcal{L}_{\text{lr-soft}} = \operatorname{SoftDTW}_{\gamma}
(\epsilon^I, \epsilon^R)$, using cosine distance as the pairwise 
cost. Both losses use $\gamma = 0.1$.

\subsection{Reconstruction Losses}

We employ three reconstruction losses to ensure geometric and 
photometric consistency with the input frames.

\noindent\textbf{Landmark Loss.}
We minimize the mean squared distance between predicted and detected 
facial landmarks, $\mathcal{L}_{\text{lm}} = \frac{1}{K}\sum_{i=1}^{K} 
\|\hat{L}_i - L_i\|_2^2$, where $\hat{L}_i$, $L_i$ are the predicted 
and detected coordinates of the $i$-th of $K$ landmarks.

\noindent\textbf{Lip-Reading Loss.}
Following SPECTRE~\cite{filntisis2023spectre}, we compute a frame-wise 
cosine similarity loss on the lip-reading embeddings,
$\mathcal{L}_{\text{lr}}
=
\frac{1}{K}\sum_{k=1}^{K}
\left(1-\cos(\epsilon_k^I,\epsilon_k^R)\right)$
penalizing per-frame articulation 
discrepancies independently of temporal alignment. Together with their 
Soft-DTW counterparts, $\mathcal{L}_{\text{lm}}$ and $\mathcal{L}_{\text{lr}}$ 
act as strict frame-level anchors while $\mathcal{L}_{\text{lm-soft}}$ 
and $\mathcal{L}_{\text{lr-soft}}$ provide temporal flexibility.

\noindent\textbf{Perceptual Loss.}
We employ a VGG16-based perceptual loss~\cite{johnson2016perceptual}, 
$\mathcal{L}_{\text{vgg}} = \sum_{l} \|\phi_l(I_R) - \phi_l(I_G)\|_1$, 
computed over the non-mouth facial region only, as lip articulation 
is already governed by the speech-driven objectives.

\noindent\textbf{Expression Regularization.}
We employ an $L_2$ regularization over the expression parameters $\mathcal{L}_{\text{reg}} = \|\psi\|_2^2$ to penalize unrealistic expressions.

\subsection{Training Strategy}
\label{sec:training_strategy}
\textbf{Total Loss.}
The full training objective combines the supervision and reconstruction 
losses with a regularization term:
\begin{equation}
    \begin{aligned}
\mathcal{L} ={}&
\lambda_{\text{sync}}\mathcal{L}_{\text{sync}}
+\lambda_{\text{lm}}\mathcal{L}_{\text{lm}}
+\lambda_{\text{lm-soft}}\mathcal{L}_{\text{lm-soft}}\\
&+\lambda_{\text{lr}}\mathcal{L}_{\text{lr}}
+\lambda_{\text{lr-soft}}\mathcal{L}_{\text{lr-soft}}
+\lambda_{\text{vgg}}\mathcal{L}_{\text{vgg}}
+\lambda_{\text{reg}}\mathcal{L}_{\text{reg}}.
\end{aligned}
\end{equation}
where each $\lambda$ term controls the relative contribution of its 
corresponding loss.

\noindent\textbf{Modality Dropout.}
To enable robust inference under missing or degraded inputs, we apply 
modality dropout during training, dropping either audio or vision with 25\% probability each and retaining both otherwise.
When visual features are dropped from the expression branch, the fusion module bypasses cross-modal filtering and propagates the audio features directly.




\noindent\textbf{Synthetic Occlusion Augmentation.}
Publicly available face video datasets mostly contain unobstructed faces, providing limited supervision for reconstruction under occlusion. To bridge this gap, we apply two forms of synthetic occlusion during training. Following~\cite{voo2022delving}, we composite random hand and object silhouettes onto contiguous frame sequences along smooth trajectories passing over the mouth region. Additionally, we synthesize mask-like overlays by constructing a textured polygon along the lower facial contour using MediaPipe~\cite{kartynnik2019mediapipe} landmarks, applied consistently across contiguous subsequences. We show examples of our synthetic occlusions in the Suppl.\ Mat.

\section{The FAVOR Benchmark}
\label{sec:favor_benchmark}

Existing 3D face datasets capture dynamic expressions and facial motion
\cite{cosker2011d3dfacs,ranjan2018coma,bolkart2023instant}, while
audiovisual datasets pair speech with dynamic 3D facial geometry
\cite{fanelli2010biwi,cudeiro2019capture,wuu2022multiface,
wu2023mmface4d,he2024emotalk3d}. However, these datasets record the
face without physical occlusions during speaking. Conversely,
occlusion-oriented benchmarks such as CO-545
\cite{selvaraju2025ofer} rely on static images and synthetic
occlusions. Our VOCASET-occl protocol similarly evaluates
audiovisual reconstruction using occluders synthetically overlaid on
otherwise clean speaking sequences.

These settings do not capture a central difficulty of real-world
audiovisual face reconstruction: the speaker may naturally adapt
their articulation when a physical object is held in front of the
mouth. Consequently, synthetic occlusions preserve the facial motion
of an unoccluded performance and cannot model the interaction between
the speaker and the occluding object. To address this limitation, we
introduce FAVOR-bench, a multiview audiovisual benchmark in which
participants speak while real everyday objects physically occlude the
mouth in the frontal view. Separate unoccluded cameras observe the performance and are used to construct a contemporaneous
per-frame 3D facial reference. To the best of our knowledge, FAVOR-bench is
the first public benchmark combining synchronized speech, real
physical mouth occlusion during speaking, and a per-frame 3D facial
reference reconstructed exclusively from separate unoccluded views.

\subsection{Dataset Capture and Protocol}
\label{sec:favor_capture}

FAVOR-bench contains recordings from 24 participants, comprising 8 female
and 16 male subjects. We adopt the seven non-neutral emotion
categories represented in MEAD~\cite{kaisiyuan2020mead}: anger,
happiness, sadness, fear, disgust, contempt, and surprise. Each
participant performs seven sentence--emotion prompts once without an occluder and once while holding a physical occluder in front of the mouth. This produces 14 multiview sequences per participant and 336 sequences in total, equally divided between clean and occluded recordings.


The occluded condition contains seven everyday objects and
interactions: a newspaper, a microphone, a fan, a mug, a gamepad, a
mobile phone, and the participant's own hand. Each occluder is
positioned primarily in front of the mouth and lower face as observed
from the frontal camera. Because the objects are physically present during speech, the recorded facial motion naturally includes any articulation changes induced by the interaction with the objects.

The capture rig consists of five Intel RealSense D435i RGB-D cameras:
one frontal camera and four cameras distributed on the left and right
sides of the participant. This arrangement ensures that, although the
mouth is occluded in the frontal view, it remains substantially
observable from the remaining cameras. Audio is recorded using an
EMEET OfficeCore M2 microphone. All RGB, depth, and audio streams are
recorded through ROS and associated with timestamps for temporal
alignment.


\subsection{Per-Frame 3D Reference Construction}
\label{sec:favor_registration}

We represent every frame using the FLAME head model
\cite{li2017flame}, adopting the FLAME 2023 topology with 5,023
vertices. The registrations are constructed using
MOCHI~\cite{filntisis2026mochi}, a multiview face-capture framework
that predicts meshes in dense semantic correspondence without
requiring registered training data. MOCHI produces a
FLAME-topology mesh from calibrated multiview observations, while its
pseudo-linear inverse-kinematics solver recovers the corresponding
FLAME identity, expression, and pose parameters.

The fitting process combines complementary semantic and geometric
observations. We use sparse facial landmarks predicted using
FAN-68~\cite{bulat2017far}, MediaPipe Face Mesh landmarks
\cite{kartynnik2019mediapipe}, and dense facial landmarks
\cite{wood2022denselandmarks}. These observations provide semantic
alignment in regions such as the mouth, eyelids, and facial contour,
where purely geometric alignment can be ambiguous.

We additionally use per-view surface-normal maps predicted by
DAViD~\cite{saleh2025david}. Motivated by the normal-guided
multiview fitting strategy of Skullptor~\cite{artru2026skullptor},
the normals rendered from the current mesh estimate are aligned with
the predicted camera-space normals. Foreground pixels are selected
using Sapiens~\cite{khirodkar2024sapiens}, preventing the normal and
depth objectives from being influenced by the background. Registered
RealSense depth observations provide an additional metric geometric
cue. The complete objective is regularized using FLAME identity and
expression priors, together with vertex- and edge-based regularization
terms.

For clean recordings, all five cameras are available during
registration. For occluded recordings, both the RGB and depth streams
of the frontal camera are excluded from the fitting process. The
reference geometry is therefore constructed exclusively from the
remaining four cameras, in which the mouth is unoccluded. 


\begin{table*}[t]
\centering
\footnotesize
\setlength{\tabcolsep}{3.5pt}
\resizebox{\textwidth}{!}{%
\begin{tabular}{lrlccccl}
\toprule
\textbf{Dataset} &
\textbf{Subj.} &
\textbf{Samples} &
\textbf{Audio} &
\textbf{MV} &
\textbf{Occlusion} &
\shortstack{\textbf{Physical mouth occlusion}\\
            \textbf{while speaking}} &
\textbf{3D Geometry} \\
\midrule

D3DFACS~\cite{cosker2011d3dfacs}
    & 10
    & 519 sequences
    & No
    & Yes
    & None
    & No
    & registered dynamic mesh \\

CoMA~\cite{ranjan2018coma}
    & 12
    & 20,466 meshes
    & No
    & Yes
    & None
    & No
    & topology-consistent mesh \\

FaMoS~\cite{bolkart2023instant}
    & 95
    & 2,660 sequences
    & No
    & Yes
    & None
    & No
    & scan and FLAME registration \\

BIWI~\cite{fanelli2010biwi}
    & 14
    & 1,109 sequences
    & Yes
    & No
    & None
    & No
    & registered dynamic mesh \\

VOCASET~\cite{cudeiro2019capture}
    & 12
    & 480 sequences
    & Yes
    & Yes
    & None
    & No
    & FLAME-topology mesh \\

Multiface~\cite{wuu2022multiface}
    & 13
    & 12--23K frames/subject
    & Yes$^{\dagger}$
    & Yes
    & None
    & No
    & topology-consistent mesh \\

MMFace4D~\cite{wu2023mmface4d}
    & 431
    & 35,904 sequences
    & Yes
    & Yes
    & None
    & No
    & topology-consistent mesh \\

EmoTalk3D~\cite{he2024emotalk3d}
    & 30
    & $\sim$20 min/subject
    & Yes
    & Yes
    & None
    & No
    & topology-consistent mesh \\

\midrule

CO-545~\cite{selvaraju2025ofer}
    & 11
    & 545 images
    & No
    & No
    & Synthetic
    & No
    & FLAME-topology mesh \\

VOCASET-occl (ours)
    & 12
    & 480 sequences
    & Yes
    & Yes
    & Synthetic 
    & No
    & FLAME-topology mesh \\

\midrule

\textbf{FAVOR-bench (ours)}
    & \textbf{24}
    & \textbf{336 sequences}
    & \textbf{Yes}
    & \textbf{Yes}
    & \textbf{Real }
    & \textbf{Yes}
    & \textbf{FLAME-topology mesh} \\

\bottomrule
\end{tabular}%
}

\caption{\textbf{Comparison of FAVOR-bench with dynamic 3D face
datasets, audiovisual talking-face datasets, and occlusion benchmarks.}
MV denotes calibrated multiview capture used to reconstruct the 3D
geometry. Sample counts follow the units reported by the respective
datasets and are therefore not directly comparable across rows.
$^{\dagger}$Multiface provides audio for its recorded speech subset.
``Physical mouth occlusion while speaking'' indicates that an object
was physically present in front of the mouth during the utterance;
synthetic overlays are not included. FAVOR-bench uniquely combines
physical mouth occlusions during speech, synchronized audio, and 3D
facial geometry reconstructed from simultaneous unoccluded views.}
\label{tab:favor_datasets}
\label{tab:favor_datasets}
\end{table*}

\subsection{Comparison with Existing Datasets}
\label{sec:favor_comparison}

Table~\ref{tab:favor_datasets} compares FAVOR-bench with representative
dynamic 3D face datasets, audiovisual talking-face datasets, and
occlusion-oriented reconstruction benchmarks. While several existing
datasets provide synchronized audio and dynamic 3D geometry, they
record speech without physical mouth occlusions. CO-545 and
VOCASET-occl introduce occlusions synthetically and therefore retain
the facial motion of the original unoccluded performance. FAVOR
instead records the occlusion and speech jointly and constructs the
3D reference from simultaneous unoccluded views.
\section{Results}

In this section, we present qualitative and quantitative evaluation results for FAVOR against state-of-the-art reconstruction methods that use visual evidence, either alone or together with audio, to reconstruct the observed face. 

\begin{table}[t]
\centering
\caption{Quantitative results on VOCASET-occl against ground-truth FLAME meshes with shared identity shape. FOCUS's vertex-based metrics are not reported due to its incompatible BFM/Basel mesh topology. All geometric metrics in mm.}
\label{tab:quantitative_shared_shape}
\footnotesize
\resizebox{\columnwidth}{!}{%
\begin{tabular}{cl|cccccccc}
\toprule
& & LV2V$\downarrow$ & FV2V$\downarrow$ & LColl (\%)$\downarrow$ & FDD-U$\downarrow$ & FDD-L$\downarrow$ & DTW-L$\downarrow$ & APCC$\uparrow$ & ACCC$\uparrow$ \\
\midrule
\multirow{2}{*}{\rotatebox{90}{\scriptsize AV}}
& FAVOR & \textbf{3.29} & 3.55 & \textbf{0.20} & 0.70 & \textbf{0.43} & \textbf{1.29} & \textbf{0.627} & \textbf{0.509} \\
& MD~\cite{hussen2020modality} & 3.67 & 4.07 & 4.73 & 0.80 & 0.59 & 1.77 & 0.472 & 0.256 \\
\midrule
\multirow{6}{*}{\rotatebox{90}{\scriptsize Visual}}
& MD-V~\cite{hussen2020modality}     & 3.93 & 4.35 & 14.57 & 0.91 & 0.66 & 1.82 & 0.286 & 0.139 \\
& SMIRK~\cite{retsinas2024smirk}        & 5.29 & 4.02 & 83.01 & 0.99 & 0.88 & 1.73 & 0.238 & 0.177 \\
& TEASER~\cite{liu2025teaser}        & 5.72 & 4.83 & 42.38 & 1.40 & 0.87 & 1.89 & 0.279 & 0.162 \\
& SHeaP~\cite{schoneveld2025sheap}   & 4.17 & 4.28 & 40.43 & 1.19 & 0.74 & 1.72 & 0.131 & 0.113 \\
& FOCUS~\cite{li2023robust}          & -- & -- & 63.52 & -- & -- & 2.99 & 0.218 & 0.067 \\
& OFER~\cite{selvaraju2025ofer}      & 3.64 & \textbf{3.44} & 9.93 & \textbf{0.69} & 1.11 & 2.03 & 0.153 & 0.111 \\
\bottomrule
\end{tabular}%
}
\end{table}

\begin{table}[t]
\centering
\caption{Quantitative results on the samples with facial occlusions from FAVOR-bench. Geometric metrics are reported in mm.}
\label{tab:quantitative_favor_occl_shared_shape}
\footnotesize
\resizebox{\columnwidth}{!}{%
\begin{tabular}{cl|cccccccc}
\toprule
& & LV2V$\downarrow$ & FV2V$\downarrow$ & LColl (\%)$\downarrow$ & FDD-U$\downarrow$ & FDD-L$\downarrow$ & DTW-L$\downarrow$ & APCC$\uparrow$ & ACCC$\uparrow$ \\
\midrule
\multirow{2}{*}{\rotatebox{90}{\scriptsize AV}}
& FAVOR & \textbf{3.34} & \textbf{3.30} & \textbf{0.12} & \textbf{0.24} & \textbf{0.42} & \textbf{1.77} & \textbf{0.594} & \textbf{0.419} \\
& MD~\cite{hussen2020modality} & 4.12 & 4.06 & 2.38 & 0.25 & 0.44 & 2.05 & 0.436 & 0.289 \\
\midrule
\multirow{6}{*}{\rotatebox{90}{\scriptsize Visual}}
& MD-V~\cite{hussen2020modality}   & 4.33 & 4.23 & 4.91 & 0.26 & 0.46 & 2.14 & 0.295 & 0.197 \\
& SMIRK~\cite{retsinas2024smirk}      & 4.48 & 3.94 & 52.58 & 0.30 & 0.47 & 2.05 & 0.261 & 0.207 \\
& TEASER~\cite{liu2025teaser}      & 4.49 & 3.96 & 18.81 & 0.27 & 0.45 & 2.24 & 0.319 & 0.245 \\
& SHeaP~\cite{schoneveld2025sheap} & 4.41 & 4.50 & 51.57 & 0.25 & \textbf{0.42} & 2.48 & 0.302 & 0.241 \\
& FOCUS~\cite{li2023robust}        & -- & -- & 11.31 & -- & -- & 3.05 & 0.381 & 0.223 \\
\bottomrule
\end{tabular}%
}
\end{table}

\subsection{Experimental Setup}
\noindent\textbf{Training Datasets.} We train FAVOR on LRS3~\cite{afouras2018lrs3}, MEAD~\cite{kaisiyuan2020mead}, and ViCo~\cite{zhou2022responsive}. LRS3 provides in-the-wild speech, while MEAD contributes varied expressions under controlled conditions. ViCo includes videos of listeners, ideal for learning non-speaking behavior.

\noindent\textbf{Baselines.}
 We consider three categories: \textbf{Audio-visual}: MD (Modality Dropout)~\cite{hussen2020modality}; \textbf{Visual-only}: SMIRK~\cite{retsinas2024smirk}, TEASER~\cite{liu2025teaser}, and SHeaP~\cite{schoneveld2025sheap}; and \textbf{Occlusion-oriented visual}: FOCUS~\cite{li2023robust} and OFER~\cite{selvaraju2025ofer}. We use the official implementations for all methods except MD, which we re-implement; further details are provided in the Suppl.\ Mat. Publicly available implementations are not provided for existing audio-visual reconstruction methods~\cite{chatziagapi2023avface,he2023speech4mesh,hussen2020modality}.

\noindent\textbf{Test Datasets.} To the best of our knowledge, no existing dataset provides talking-face videos under occlusion with reliable ground-truth annotations for 3D face reconstruction evaluation. To address this, we evaluate FAVOR on two complementary benchmarks covering synthetic and real physical occlusions: VOCASET-occl and FAVOR-bench. VOCASET-occl is built upon the widely used dataset  VOCASET~\cite{cudeiro2019capture} and create occluded variants by generating realistic hand and microphone occlusions using Gemini 2.5 Flash Image~\cite{gemini_team_2025_gemini25}. Note that these occlusions are generated via a different procedure than the training augmentations.


For each VOCASET subject, we generate three occlusion styles involving hands and/or microphones. VOCASET-occl contains all 40 sentences for each of the 12 subjects, with the occlusion duration randomly sampled between 20\% and 100\% of each sequence. Evaluation is performed against the provided ground-truth FLAME meshes. We additionally evaluate on FAVOR-bench to assess performance under real physical mouth occlusions. 
Neither VOCASET nor FAVOR-bench is used for training or model selection. At test time, FAVOR receives only the frontal monocular RGB video and its corresponding audio. 

\noindent\textbf{Evaluation and Metrics.} For each sequence, we align the predicted mesh to the ground-truth mesh: spatial metrics use per-frame alignment, while temporal metrics align only the first frame to preserve motion dynamics. To isolate expression accuracy from shape estimation, we replace all methods' identity blendshapes with those predicted by SHeaP~\cite{schoneveld2025sheap}, the top shape estimator on NoW~\cite{sanyal2019learning} after MICA~\cite{zielonka2022mica}, which we exclude to avoid bias since the identity encoders of both SMIRK and FAVOR are trained with MICA supervision.
We report the following metrics, following~\cite{danvevcek2023emotional,sun2024diffposetalk}. \textbf{LV2V / FV2V}: mean vertex-to-vertex $\ell_2$ distance over the lip or full-face region ($\downarrow$, mm). Note that geometric vertex errors do not necessarily correlate with perceptual quality, but we report them for completeness. \textbf{LColl}: percentage of frames with upper-to-lower lip penetration, measuring physically implausible reconstruction artifacts ($\downarrow$, \%). \textbf{FDD-U / FDD-L}: deviation in per-vertex temporal motion magnitude for upper-face and lip regions ($\downarrow$, mm). \textbf{DTW-L}: path-normalized DTW distance on the mouth-aperture time series ($\downarrow$, mm). \textbf{APCC / ACCC}: Pearson and Lin's concordance correlation of the mouth aperture signal ($\uparrow$). Detailed evaluation protocol and definitions are provided in the Suppl.\ Mat.


\subsection{Quantitative Results}
\noindent\textbf{VOCASET-occl.} Table~\ref{tab:quantitative_shared_shape} reports results on the VOCASET-occl dataset against ground-truth FLAME meshes. In the audiovisual setting, FAVOR outperforms MD across all the metrics by a substantial margin, achieving the lowest geometric error (3.29\,mm LV2V) and the highest temporal correlation (0.627 APCC, 0.509 ACCC). Compared with the visual-only baselines, FAVOR also achieves the strongest overall performance, particularly in lip collision, lower-face motion, and temporal correlation. Among these methods, SMIRK and TEASER exhibit high lip collision rates (83\% and 42\%), while OFER achieves competitive geometric accuracy but performs less favorably on the temporal metrics.

\noindent\textbf{FAVOR-bench.} Table~\ref{tab:quantitative_favor_occl_shared_shape} reports results on the occluded-face subset of FAVOR-bench. FAVOR achieves the best overall performance across the evaluated metrics, outperforming both audiovisual and visual-only methods in geometric accuracy, lip collision, temporal motion, and correlation. Together with the results on VOCASET-occl, these findings demonstrate that FAVOR remains consistently robust under both realistic synthetic and real physical occlusions.

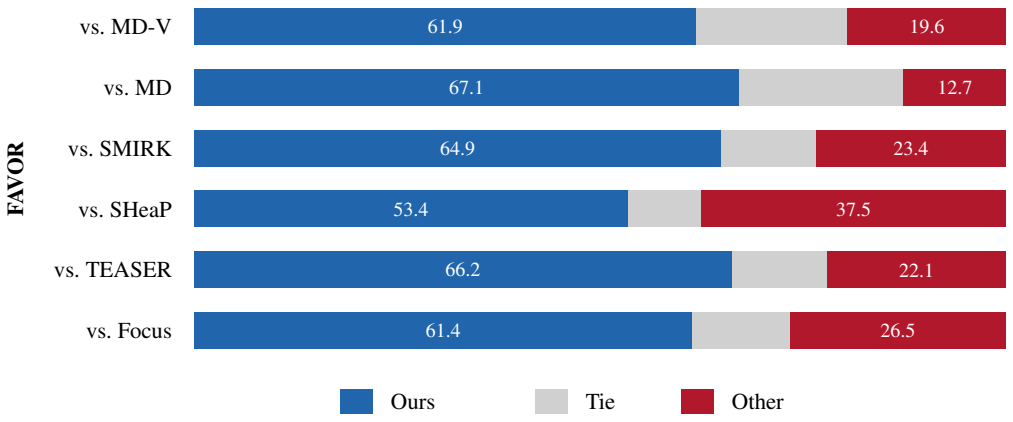
\begin{figure}[t!]
\centering
\resizebox{0.8\columnwidth}{!}{%
\begin{tikzpicture}
\definecolor{ourscolor}{HTML}{2166AC}
\definecolor{tiecolor}{HTML}{D0D0D0}
\definecolor{othercolor}{HTML}{B2182B}

\newcommand{\barheight}{0.45}
\newcommand{\rowspacing}{0.75}

\node[font=\footnotesize\bfseries, rotate=90]
at (-2.2, {(5*\rowspacing+\barheight)/2}) {FAVOR};

\pgfmathsetmacro{\rowY}{0}
\pgfmathsetmacro{\oA}{61.4}
\pgfmathsetmacro{\tA}{12.0}
\fill[ourscolor] (0,\rowY) rectangle (\oA/10,\rowY+\barheight);
\fill[tiecolor] (\oA/10,\rowY) rectangle ({(\oA+\tA)/10},\rowY+\barheight);
\fill[othercolor] ({(\oA+\tA)/10},\rowY) rectangle (10,\rowY+\barheight);
\node[anchor=east,font=\footnotesize] at (-0.15,\rowY+\barheight/2) {vs.\ Focus};
\node[font=\scriptsize,white] at (\oA/20,\rowY+\barheight/2) {61.4};
\node[font=\scriptsize,white] at ({(\oA+\tA)/10+(10-(\oA+\tA)/10)/2},\rowY+\barheight/2) {26.5};

\pgfmathsetmacro{\rowY}{1*\rowspacing}
\pgfmathsetmacro{\oA}{66.2}
\pgfmathsetmacro{\tA}{11.8}
\fill[ourscolor] (0,\rowY) rectangle (\oA/10,\rowY+\barheight);
\fill[tiecolor] (\oA/10,\rowY) rectangle ({(\oA+\tA)/10},\rowY+\barheight);
\fill[othercolor] ({(\oA+\tA)/10},\rowY) rectangle (10,\rowY+\barheight);
\node[anchor=east,font=\footnotesize] at (-0.15,\rowY+\barheight/2) {vs.\ TEASER};
\node[font=\scriptsize,white] at (\oA/20,\rowY+\barheight/2) {66.2};
\node[font=\scriptsize,white] at ({(\oA+\tA)/10+(10-(\oA+\tA)/10)/2},\rowY+\barheight/2) {22.1};

\pgfmathsetmacro{\rowY}{2*\rowspacing}
\pgfmathsetmacro{\oA}{53.4}
\pgfmathsetmacro{\tA}{9.1}
\fill[ourscolor] (0,\rowY) rectangle (\oA/10,\rowY+\barheight);
\fill[tiecolor] (\oA/10,\rowY) rectangle ({(\oA+\tA)/10},\rowY+\barheight);
\fill[othercolor] ({(\oA+\tA)/10},\rowY) rectangle (10,\rowY+\barheight);
\node[anchor=east,font=\footnotesize] at (-0.15,\rowY+\barheight/2) {vs.\ SHeaP};
\node[font=\scriptsize,white] at (\oA/20,\rowY+\barheight/2) {53.4};
\node[font=\scriptsize,white] at ({(\oA+\tA)/10+(10-(\oA+\tA)/10)/2},\rowY+\barheight/2) {37.5};

\pgfmathsetmacro{\rowY}{3*\rowspacing}
\pgfmathsetmacro{\oA}{64.9}
\pgfmathsetmacro{\tA}{11.7}
\fill[ourscolor] (0,\rowY) rectangle (\oA/10,\rowY+\barheight);
\fill[tiecolor] (\oA/10,\rowY) rectangle ({(\oA+\tA)/10},\rowY+\barheight);
\fill[othercolor] ({(\oA+\tA)/10},\rowY) rectangle (10,\rowY+\barheight);
\node[anchor=east,font=\footnotesize] at (-0.15,\rowY+\barheight/2) {vs.\ SMIRK};
\node[font=\scriptsize,white] at (\oA/20,\rowY+\barheight/2) {64.9};
\node[font=\scriptsize,white] at ({(\oA+\tA)/10+(10-(\oA+\tA)/10)/2},\rowY+\barheight/2) {23.4};

\pgfmathsetmacro{\rowY}{4*\rowspacing}
\pgfmathsetmacro{\oA}{67.1}
\pgfmathsetmacro{\tA}{20.3}
\fill[ourscolor] (0,\rowY) rectangle (\oA/10,\rowY+\barheight);
\fill[tiecolor] (\oA/10,\rowY) rectangle ({(\oA+\tA)/10},\rowY+\barheight);
\fill[othercolor] ({(\oA+\tA)/10},\rowY) rectangle (10,\rowY+\barheight);
\node[anchor=east,font=\footnotesize] at (-0.15,\rowY+\barheight/2) {vs.\ MD};
\node[font=\scriptsize,white] at (\oA/20,\rowY+\barheight/2) {67.1};
\node[font=\scriptsize,white] at ({(\oA+\tA)/10+(10-(\oA+\tA)/10)/2},\rowY+\barheight/2) {12.7};

\pgfmathsetmacro{\rowY}{5*\rowspacing}
\pgfmathsetmacro{\oA}{61.9}
\pgfmathsetmacro{\tA}{18.6}
\fill[ourscolor] (0,\rowY) rectangle (\oA/10,\rowY+\barheight);
\fill[tiecolor] (\oA/10,\rowY) rectangle ({(\oA+\tA)/10},\rowY+\barheight);
\fill[othercolor] ({(\oA+\tA)/10},\rowY) rectangle (10,\rowY+\barheight);
\node[anchor=east,font=\footnotesize] at (-0.15,\rowY+\barheight/2) {vs.\ MD-V};
\node[font=\scriptsize,white] at (\oA/20,\rowY+\barheight/2) {61.9};
\node[font=\scriptsize,white] at ({(\oA+\tA)/10+(10-(\oA+\tA)/10)/2},\rowY+\barheight/2) {19.6};

\fill[ourscolor] (1.8,-0.8) rectangle (2.2,-0.5);
\node[anchor=west,font=\footnotesize] at (2.3,-0.65) {Ours};

\fill[tiecolor] (4.2,-0.8) rectangle (4.6,-0.5);
\node[anchor=west,font=\footnotesize] at (4.7,-0.65) {Tie};

\fill[othercolor] (6.0,-0.8) rectangle (6.4,-0.5);
\node[anchor=west,font=\footnotesize] at (6.5,-0.65) {Other};

\end{tikzpicture}%
}
\caption{
Bars show preference rates (\%) for our method (blue), ties (gray), and the competitor (red).
}
\label{fig:user_study}
\end{figure}

\begin{table}[t]
\centering
\caption{Ablation study on VOCASET-occl. Bold indicates best result. Geometric metrics are in mm.}
\label{tab:ablation_pretrain}
\scriptsize
\setlength{\tabcolsep}{2.5pt}
\renewcommand{\arraystretch}{0.95}
\resizebox{\columnwidth}{!}{%
\begin{tabular}{l|cccccccc}
\toprule
& LV2V$\downarrow$ & FV2V$\downarrow$ & LColl (\%)$\downarrow$ &
FDD-U$\downarrow$ & FDD-L$\downarrow$ & DTW-L$\downarrow$ &
APCC$\uparrow$ & ACCC$\uparrow$ \\
\midrule
Base      & 3.04 & 3.34 & \textbf{1.74} & \textbf{0.68} & \textbf{0.45} & \textbf{1.44} & \textbf{0.58} & \textbf{0.44} \\
-- Fusion & \textbf{2.85} & \textbf{3.25} & 3.49 & 0.72 & 0.47 & 1.48 & 0.46 & 0.33 \\
-- Sync   & 3.53 & 3.42 & 8.01 & 0.74 & 0.50 & 1.82 & 0.41 & 0.24 \\
-- Occl   & 4.59 & 4.10 & 17.54 & 0.88 & 0.63 & 2.21 & 0.37 & 0.16 \\
-- DTW    & 3.64 & 3.99 & 7.33 & 0.78 & 0.46 & 1.46 & 0.44 & 0.31 \\
\bottomrule
\end{tabular}%
}
\end{table}

\begin{table}[t]
\centering
\caption{Quantitative results on FAVOR-bench comparing our full audio--visual model with its visual-only setting.}
\label{tab:ablation_audio_favor}
\scriptsize
\setlength{\tabcolsep}{2.5pt}
\renewcommand{\arraystretch}{0.95}
\resizebox{\columnwidth}{!}{%
\begin{tabular}{l|cccccccc}
\toprule
& LV2V$\downarrow$ & FV2V$\downarrow$ & LColl (\%)$\downarrow$ &
FDD-U$\downarrow$ & FDD-L$\downarrow$ & DTW-L$\downarrow$ &
APCC$\uparrow$ & ACCC$\uparrow$ \\
\midrule
FAVOR      & \textbf{3.34} & \textbf{3.30} & \textbf{0.12} & \textbf{0.24} & \textbf{0.42} & \textbf{1.77} & \textbf{0.594} & \textbf{0.419} \\
-- Audio  & 3.66 & 3.38 & 0.50 & \textbf{0.24} & 0.47 & 2.17 & 0.334 & 0.206 \\
\bottomrule
\end{tabular}%
}
\end{table}

\begin{figure*}[h]
    \centering
    \begin{subfigure}[t]{\textwidth}
        \centering
        \includegraphics[width=1\textwidth]{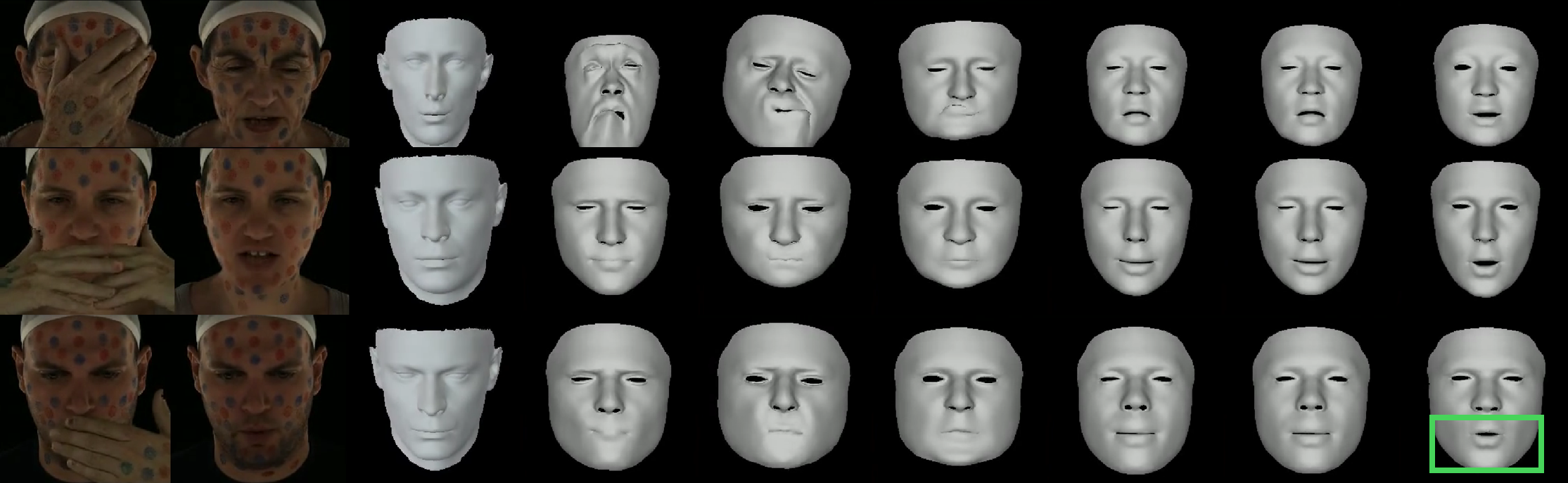}
        \caption{VOCASET-occl. From left to right: occluded input, non-occluded input (for reference), Focus~\cite{li2023robust}, SMIRK~\cite{retsinas2024smirk}, TEASER~\cite{liu2025teaser}, SHeaP~\cite{schoneveld2025sheap}, MD-V~\cite{hussen2020modality}, MD~\cite{hussen2020modality}, FAVOR.}
        \label{fig:qual_vocaset}
    \vspace{5mm}
    \end{subfigure}
    \begin{subfigure}[t]{\textwidth}
        \centering
        \includegraphics[width=0.83\textwidth]{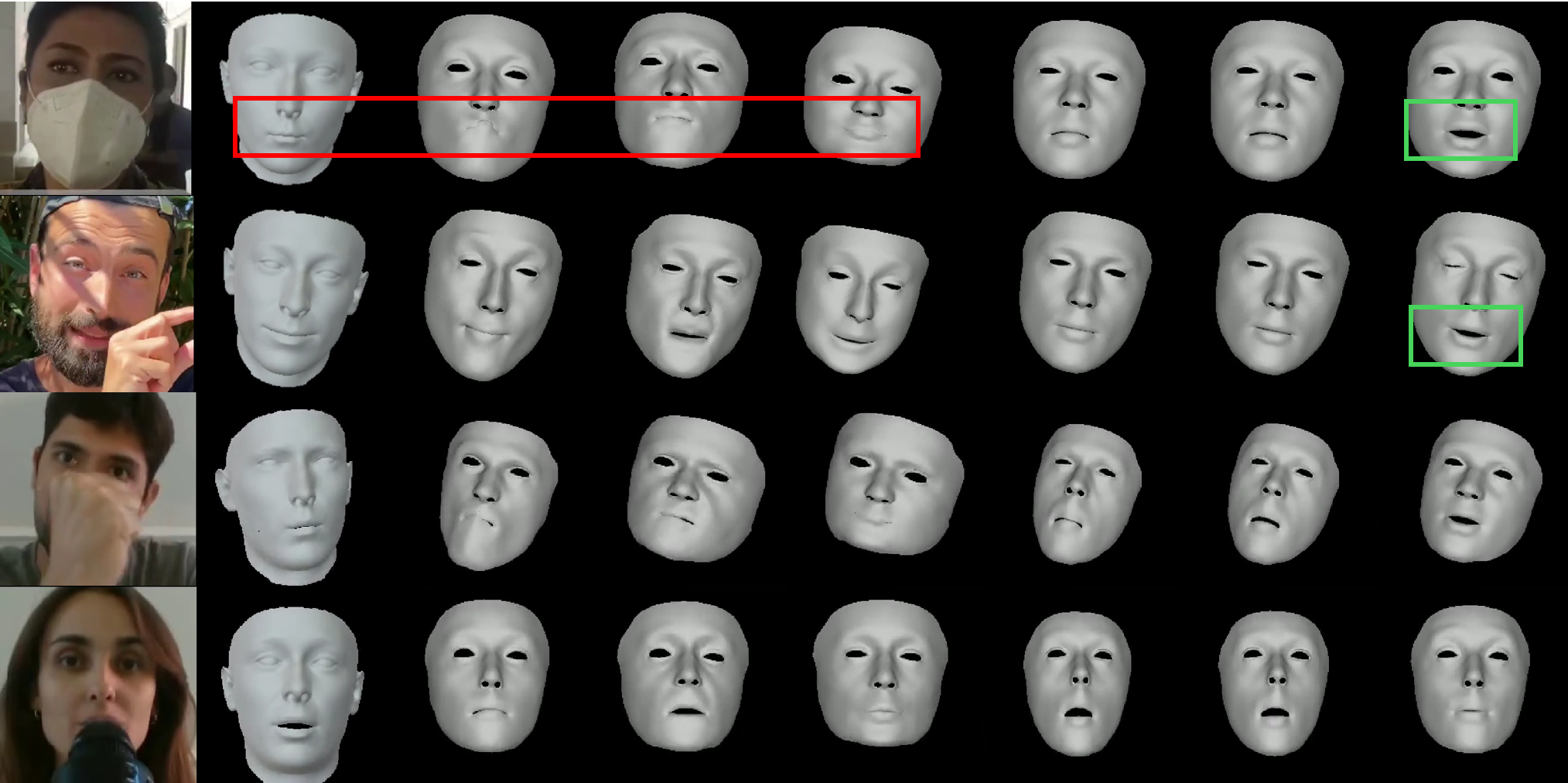}
        \caption{Results for clips with real physical occlusions. The first two rows show in-the-wild sequences from CelebV-Text~\cite{yu2023celebv}, while the last two present samples from our introduced FAVOR benchmark.From left to right: occluded input, Focus~\cite{li2023robust}, SMIRK~\cite{retsinas2024smirk}, TEASER~\cite{liu2025teaser}, SHeaP~\cite{schoneveld2025sheap}, MD-V~\cite{hussen2020modality}, MD~\cite{hussen2020modality}, FAVOR.}
        \label{fig:qual_celeb}
    \end{subfigure}
    \caption{Qualitative comparisons under occlusion. Red boxes denote reconstruction artifacts; green boxes highlight accurate lip articulation.}
    \label{fig:qualitative}
\end{figure*}

\subsection{Qualitative Results}

Figures~\ref{fig:qual_vocaset} and~\ref{fig:qual_celeb} show qualitative comparisons on VOCASET-occl, in-the-wild sequences from CelebV-Text and FAVOR-bench, respectively.

\subsection{Ablation Studies}

We ablate key components of FAVOR on VOCASET-occl, reporting results in Table~\ref{tab:ablation_pretrain}. The base model is trained with core losses (landmarks, sync, DTW) without lipreading and VGG perceptual losses.

\noindent\textbf{Cross-Attention Fusion.} Replacing cross-attention with simple concatenation (\textit{-- Fusion}) slightly improves vertex errors but degrades all motion-oriented metrics.

\noindent\textbf{Sync Loss.} Removing the contrastive sync loss (\textit{-- Sync}) significantly degrades temporal alignment: APCC drops from 0.58 to 0.41 and LColl rises sharply confirming that the sync loss is critical for learning temporally coherent audiovisual representations. 

\noindent\textbf{Occlusion Augmentation.} Training without synthetic occlusions (\textit{-- Occl}) leads to the largest overall degradation, with LColl exceeding 17\% confirming that occlusion augmentation is essential for robust reconstruction.

\noindent\textbf{Soft-DTW.} Removing the DTW objective (\textit{-- DTW}) increases spatial error and LColl while reducing correlation metrics, validating that Soft-DTW supervision helps preserve coherent mouth motion under small local temporal variations.

To assess the complementary contribution of audio under occlusion, we compare the full FAVOR model, with its visual-only setting on the occluded samples of FAVOR-bench; results are reported in Table~\ref{tab:ablation_audio_favor}. As shown, removing the audio modality degrades performance across the metrics, indicating that audio provides useful complementary cues for recovering articulatory facial motion when the mouth region is visually occluded.

\subsection{User Study} 
We conducted a pairwise perceptual study on challenging sequences using two datasets: VOCASET-occl, containing synthetic occlusions, and in-the-wild CelebV-Text clips with real-world occlusions. Participants were shown an input video alongside two 3D reconstructions - one from our method and one from a baseline - and were asked to select the one with more plausible and better synchronized facial motion, with a tie option. The presentation order was randomized. Each participant answered 24 questions: 12 from VOCASET-occl and 12 from CelebV-Text. A total of 50 users completed the study. Results in Fig.~\ref{fig:user_study} show that FAVOR is consistently preferred over all competing methods.


\section{Conclusion}
We presented FAVOR, an audio--visual framework for 4D face reconstruction under occlusion. FAVOR combines locality-constrained cross-modal attention, contrastive audiovisual supervision, and Soft-DTW temporal supervision. Experiments on both synthetic and real physical occlusions demonstrate state-of-the-art performance and show that audio is particularly beneficial for recovering mouth motion when visual evidence is limited. Overall, FAVOR improves the robustness of monocular 4D face reconstruction in challenging occluded talking-face scenarios.

\section*{Acknowledgment}
\noindent
\begin{minipage}[c]{0.15\linewidth}
    \includegraphics[width=\linewidth]{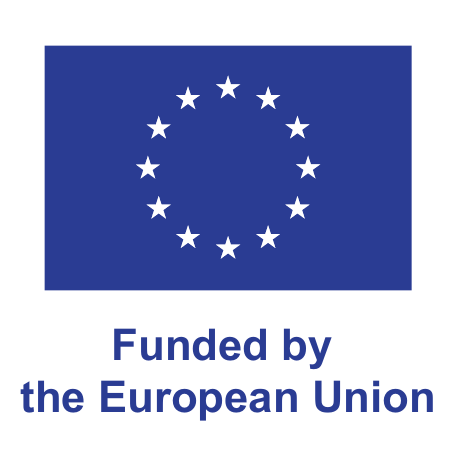}
\end{minipage}%
\hspace{0.5em}%
\begin{minipage}[c]{0.80\linewidth}
    This project is funded by the European Union under Horizon Europe
    (grant No.~101136568 -- HERON).
\end{minipage}

\par\vspace{0.3em}
\noindent
We acknowledge the EuroHPC Joint Undertaking for granting us access
to Leonardo at CINECA, Italy, under project EHPC-DEV-2026D04-088.

{
    \small
    \bibliographystyle{ieeenat_fullname}
    \bibliography{main}
}

\end{document}


\maketitle

This document provides supplementary material for our main paper. We include implementation details (Sec.~\ref{sec:impl}), details on the Modality Dropout re-implementation (Sec.~\ref{sec:md_reimpl}), synthetic occlusion augmentation examples (Sec.~\ref{sec:synth_occl}), test set occlusion examples (Sec.~\ref{sec:test_occl}), the detailed evaluation protocol (Sec.~\ref{sec:eval_protocol}), user study details (Sec.~\ref{sec:user_study}), computational aspects (Sec.~\ref{sec:comp}), additional qualitative results (Sec.~\ref{sec:additional_qual}), limitations (Sec.~\ref{sec:limitations}) and ethical considerations(Sec.~\ref{sec:ethics}).

\section{Implementation Details}
\label{sec:impl}


\noindent\textbf{Experimental Setup.}
Before training the audiovisual model, we pretrain all three encoders (pose, shape, and expression) using only the visual modality for 50 epochs. The model is supervised with a landmark loss, an expression regularization term, a temporal smoothing loss, and a shape regularizer that imposes identity consistency with respect to a pre-trained network~\cite{danecek2022emoca}. Synthetic occlusions are also applied to the training dataset.

During core training, we use both audio and visual modalities and train for 10 epochs. The pose and shape encoders are kept frozen from pretraining, and the neural image-to-image translator, adopted from SMIRK~\cite{retsinas2024smirk}, is also kept frozen throughout.

\noindent\textbf{Loss Weights.}
The loss weights in Eq.~5 of the main paper are set as follows:
$\lambda_{\text{sync}} = 0.1$,
$\lambda_{\text{lm}} = 100$,
$\lambda_{\text{lm-soft}} = 5\mathrm{e}{-4}$,
$\lambda_{\text{lr}} = 0.8$,
$\lambda_{\text{lr-soft}} = 5\mathrm{e}{-4}$,
$\lambda_{\text{vgg}} = 5$,
$\lambda_{\text{reg}} = 1\mathrm{e}{-3}$.
The contrastive synchronization loss (Eq.~4) uses temperature $\tau_c = 7\mathrm{e}{-2}$.

\noindent\textbf{Optimizer and Schedule.}
We train with Adam optimizer, initial learning rate $1\mathrm{e}{-3}$, with cosine-annealing, restarted at each epoch. Batch size is 8 sequences of 25 frames each.

\noindent\textbf{Architecture Details.}
The cross-modal attention module uses 4 heads and the locality bandwidth is $\tau = 5$ frames. The temporal convolution block $\mathcal{F}$ consists of two 1D convolutional layers with kernel sizes 7 and 5 respectively, each followed by Batch Normalization and ReLU activation.


\noindent\textbf{Hardware and Training Time.}
All models are trained on 1 NVIDIA H100 GPUs. Total training time is approximately 1 day.

\section{Modality Dropout Re-implementation}
\label{sec:md_reimpl}


Since no publicly available implementation exists for Modality Dropout (MD)~[24], we re-implement it within our framework to ensure a fair comparison. Our re-implementation closely follows the principles described in the original paper, with the following specific configuration choices:

\begin{itemize}
    \item \textbf{Fusion Strategy:} Instead of the locality-constrained cross-modal attention module proposed in FAVOR, the MD baseline fuses visual and acoustic features using straightforward feature concatenation along the channel dimension.
    \item \textbf{Dropout Probabilities:} During training, we drop the acoustic modality with a probability of $25\%$ (vision-only mode) and the visual modality with a probability of $25\%$ (audio-only mode), leaving $50\%$ of the batches as fully audio-visual.
    \item \textbf{Loss Masking:} Following the original paper, when the visual modality is dropped (audio-only mode), all visual-dependent spatial losses---such as the 2D landmark loss, photometric reconstruction loss, and perceptual VGG loss---are explicitly masked out. 
    \item \textbf{Fair Supervision:} To ensure a strictly fair comparison against our method, we train the MD baseline using the exact same advanced supervisory signals as FAVOR. Specifically, we augment the original MD formulation by including both the lip-reading loss and the masked VGG perceptual loss mentioned in our main manuscript.
\end{itemize}

\section{Synthetic Occlusion Augmentation Examples}
\label{sec:synth_occl}

\begin{figure}[t]
    \centering
    \includegraphics[width=\linewidth]{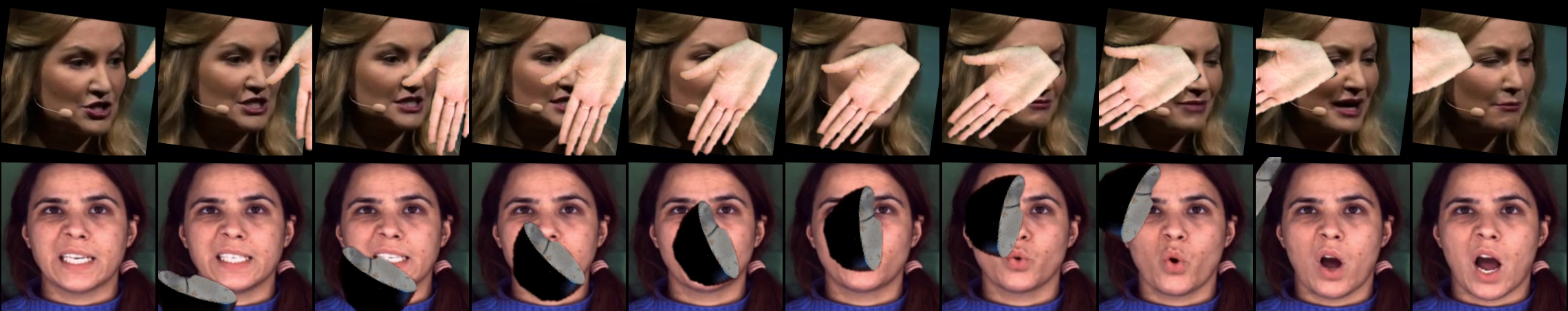}
    \includegraphics[width=\linewidth]{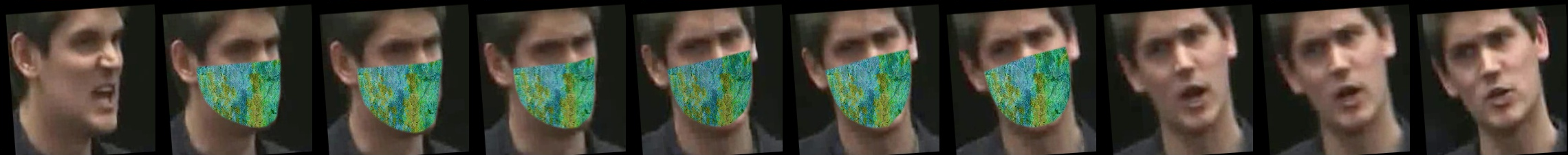}
    \caption{Examples of synthetic occlusion augmentations applied during training. Up: hand and object silhouette composites. Down: mask overlays along the lower face contour.}
    \label{fig:synth_occl}
\end{figure}

Figure~\ref{fig:synth_occl} shows examples of the two synthetic occlusion types used during training. With a probability of $50\%$, a synthetic occlusion is applied to the input, sampled from two types (Sec.~3.6 of the main paper): (a)~hand and object silhouette, and (b)~mask overlays constructed along the lower facial contour using MediaPipe landmarks.


\section{Test Set Occlusion Examples}
\label{sec:test_occl}

\begin{figure}[t]
    \centering

    \begin{subfigure}[t]{0.48\linewidth}
        \centering
        \includegraphics[width=\linewidth]{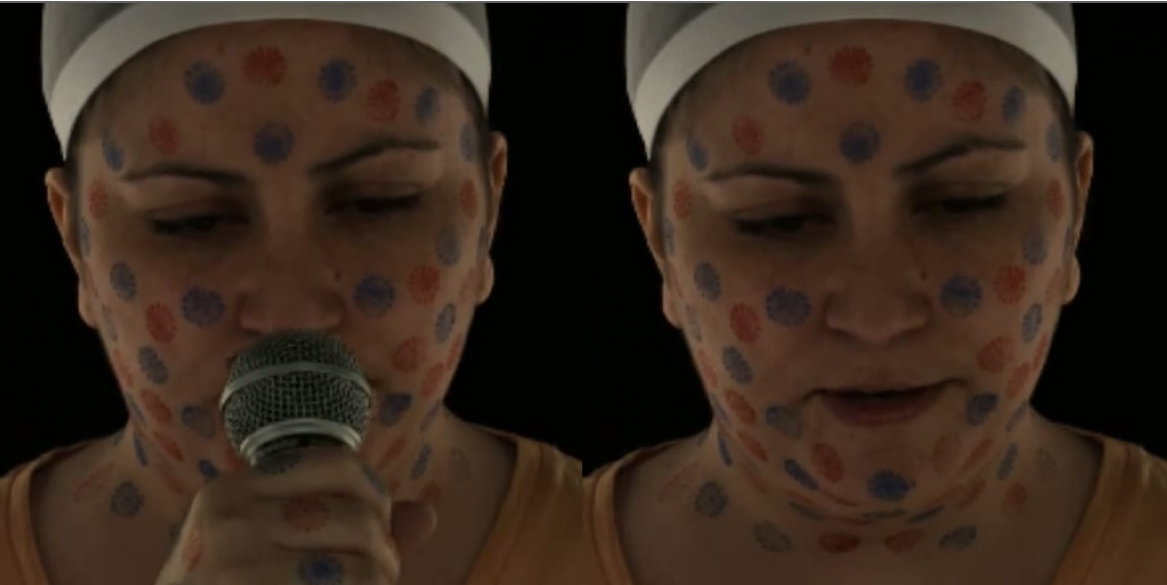}
    \end{subfigure}
    \hfill
    \begin{subfigure}[t]{0.48\linewidth}
        \centering
        \includegraphics[width=\linewidth]{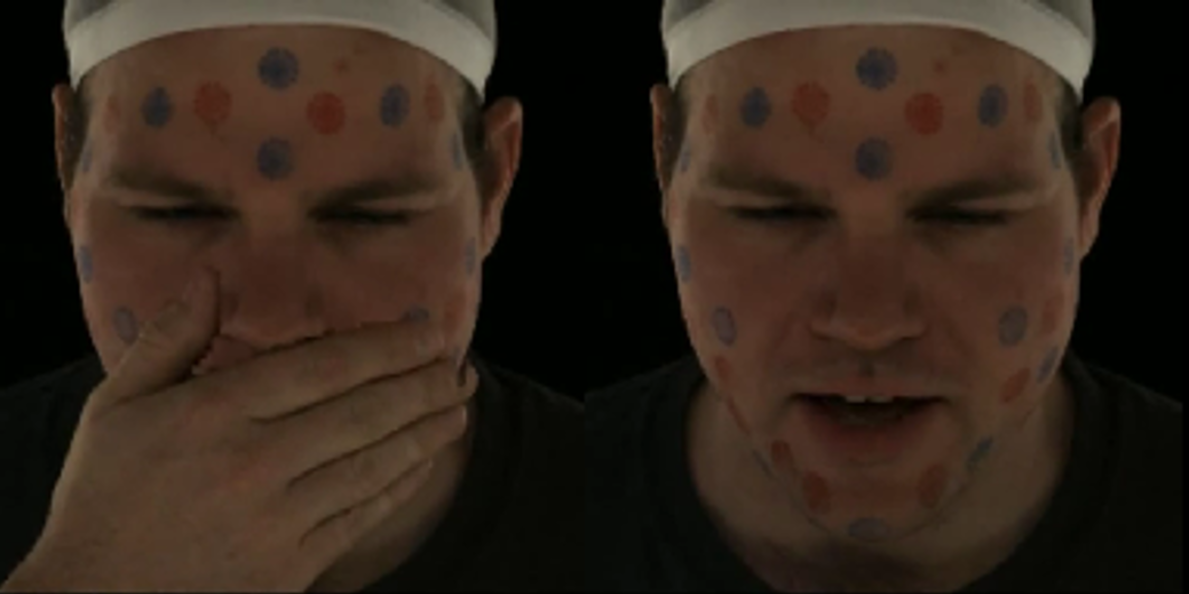}
    \end{subfigure}

    \caption{Examples from our synthetically occluded test sets. For each sample, we show the original and the occluded frame generated with Gemini Flash 2.5 Image and dynamically composited over the speaking subject.}
    \label{fig:test_occl_examples}
\end{figure}

\noindent\textbf{VOCASET-occl.}
Figure~\ref{fig:test_occl_examples} shows examples from our VOCASET-occl benchmark. We generate occluder assets (hands, microphones, and combinations) with Gemini Flash 2.5 Image~\cite{gemini_team_2025_gemini25}, providing a sample frame of each subject as input so that the generated occluders match the subject's skin tone, lighting, and appearance. We then extract alpha masks for each asset using SAM~3~\cite{sam3} for clean compositing. Because these test-time occluders are produced by a different process than the training-time silhouettes (Sec.~\ref{sec:synth_occl}), they do not introduce evaluation bias.

To composite the static assets onto dynamic video, we track mouth landmarks with MediaPipe across the target frames. The occluder is placed at the mean mouth center via a local 2D translation search that ensures at least 80\% pixel coverage of the mouth region. We then perturb the position over time with smoothed random noise to simulate natural drift (\eg a hand shifting while the subject speaks), enforcing the coverage constraint at every frame. Compositing uses standard alpha blending.

\begin{figure}[t]
    \centering
    \includegraphics[width=0.7\linewidth]{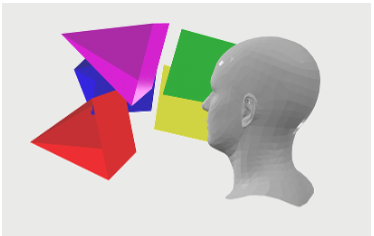}
    \caption{FAVOR-bench camera configuration. Schematic illustration of the frontal and side camera setup used during capture.}
    \label{fig:favor_capture}
\end{figure}

\begin{figure}[t]
    \centering

    \includegraphics[height=2.2cm]{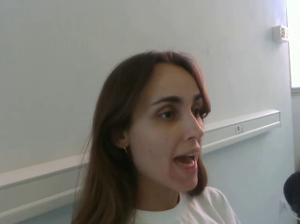}
    \hfill
    \includegraphics[height=2.2cm]{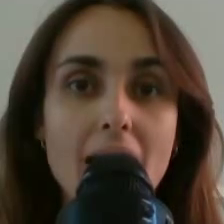}
    \hfill
    \includegraphics[height=2.2cm]{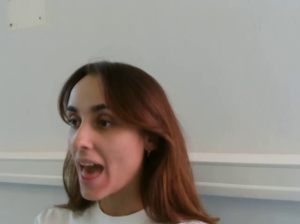}

    \vspace{0.3em}

    \includegraphics[height=2.2cm]{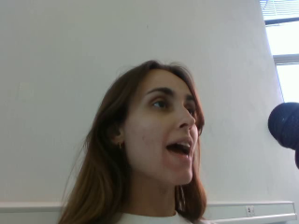}
    \hfill
    \includegraphics[height=2.2cm]{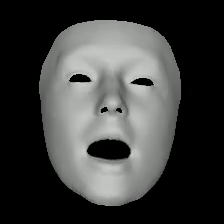}
    \hfill
    \includegraphics[height=2.2cm]{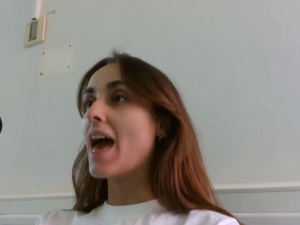}

    \caption{FAVOR-bench multi-view example. Top row: left-side view, cropped frontal view used as model input, and right-side view. Bottom row: second left-side view, registered FLAME reference mesh, and second right-side view. The four side views are used to construct the reference mesh, while the frontal view is used for model inference.}
    \label{fig:benchmark_examples}
\end{figure}

\noindent\textbf{FAVOR-bench.}
Figure~\ref{fig:favor_capture} illustrates the FAVOR-bench capture setup
and representative synchronized views from the different cameras. In
contrast to VOCASET-occl, the occluders are physically present while the
participants speak, allowing the recorded facial motion to reflect the
natural interaction with the object. The frontal camera provides the
monocular input used for evaluation, while the remaining unobstructed
views are used only to construct the corresponding per-frame 3D reference
meshes. Figure~\ref{fig:benchmark_examples} shows examples of the occluded
frontal view together with the simultaneous observations from the other
cameras for different physical occluders.  

Camera intrinsics and inter-camera extrinsics are estimated using a
metric planar checkerboard and subsequently refined through global bundle
adjustment. Depth is registered to the corresponding RGB stream and
provides an additional metric cue during 3D reference construction.
Participants are recorded without facial markers or hair caps and are
asked to maintain sufficient facial visibility from the side cameras.

All participants were informed about the purpose of the study, the acquisition of RGB-D video and audio, the processing of these recordings for 4D facial reconstruction, and the intended use of the data for research. Written informed consent was obtained from all participants before recording, including consent for the use and public release of the collected data and derived 3D facial representations for research purposes.

\section{Evaluation Protocol and Metric Definitions}
\label{sec:eval_protocol}
 
\noindent\textbf{Identity Normalization.}
To isolate expression accuracy from shape estimation, we replace all methods' identity blendshapes with those predicted by SHeaP \cite{schoneveld2025sheap}, the top shape estimator on NoW\cite{sanyal2019learning} after MICA~\cite{zielonka2022mica} (excluded since SMIRK and FAVOR share MICA-supervised identity encoders).
 
\noindent\textbf{VOCASET-occl.}
We procrustes-align (translation, rotation, uniform scale) predicted meshes to the ground-truth FLAME meshes. Spatial metrics use per-frame alignment; temporal metrics align only the first frame to preserve motion dynamics. All values in mm.
 
\noindent\textbf{Mouth Aperture.}
Defined as the $\ell_2$ distance between the upper and lower lip midpoint vertices. For FLAME-based methods and for FOCUS (BFM topology) we select the corresponding upper and lower lip vertices from each mesh topology.
 
\noindent\textbf{Metric Definitions.}
\begin{itemize}
    \item \textbf{LV2V / FV2V} ($\downarrow$): Mean per-vertex $\ell_2$ distance over the lip or full-face region.
    \item \textbf{LColl} ($\downarrow$, \%): Percentage of frames with upper-to-lower lip vertex penetration.
    \item \textbf{FDD-U / FDD-L} ($\downarrow$): Mean absolute difference of per-vertex temporal standard deviations between prediction and ground-truth, for the upper-face and lip regions respectively.
    \item \textbf{DTW-L} ($\downarrow$): Path-normalized DTW distance on the mouth-aperture time series.
    \item \textbf{APCC} ($\uparrow$): Pearson correlation of the mouth-aperture signal.
    \item \textbf{ACCC} ($\uparrow$): Lin's concordance correlation of the mouth-aperture signal.
\end{itemize}

\section{User Study Details}
\label{sec:user_study}

We conducted a pairwise preference study with 50 participants. Each participant answered 24 questions, split evenly between sequences from VOCASET-occl and in-the-wild clips from CelebV-Text~\cite{yu2023celebv} depicting occlusions and other challenging conditions. 

\begin{figure}[t]
    \centering
    \includegraphics[width=1\linewidth]{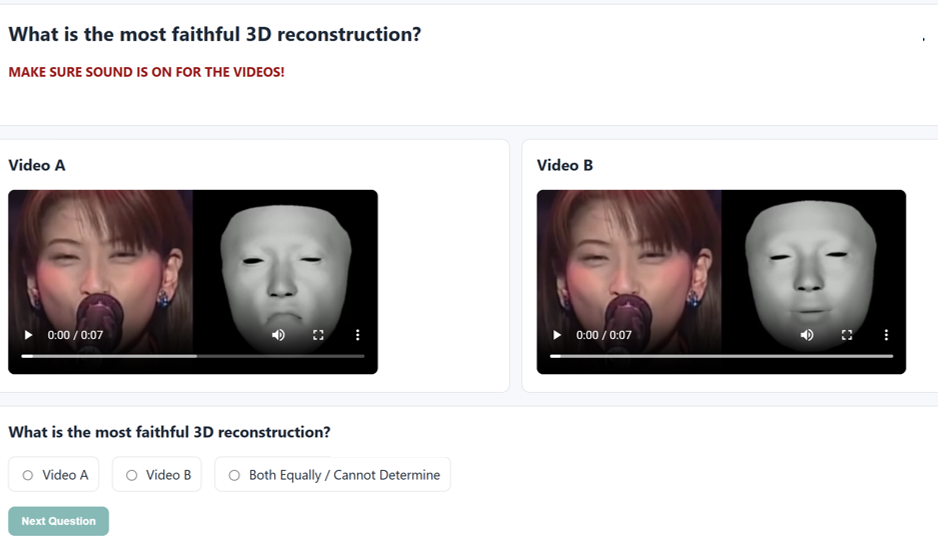}
    \caption{User study interface. Each video shows the input and a 3D reconstruction side by side. The left/right assignment of methods is randomized.}
    \label{fig:user_study}
\end{figure}

For each question (Fig.~\ref{fig:user_study}), participants were shown two videos (A and B), each displaying the input alongside a 3D reconstruction. Participants were instructed to keep sound on and asked: ``\textit{What is the most faithful 3D reconstruction?}'' with options Video~A, Video~B, or Both Equally\,/\,Cannot Determine. The left/right assignment was randomized per question.

\section{Computational Aspects}
\label{sec:comp}
 
Table~\ref{tab:inference} reports average per-clip inference times and model sizes on VOCASET-occl, measured on a single NVIDIA A100 GPU.
 
Despite processing both audio and video, FAVOR runs at 37\,ms per clip, comparable to vision-only regression methods like SMIRK and TEASER. The cross-attention module adds negligible overhead over the simple concatenation used by MD (33\,ms). In contrast, the generative OFER model requires 24\,s per clip and contains substantially more parameters than FAVOR.
 
\begin{table}[h]
    \centering
    \caption{Average per-clip inference time and model size. Times calculated on a single NVIDIA A100.}
    \label{tab:inference}
    \begin{tabular}{lcc}
        \toprule
        \textbf{Method} & \textbf{ms\,/\,clip} & \textbf{Params (M)} \\
        \midrule
        SMIRK~\cite{retsinas2024smirk} & 28 & 3.6 \\
        TEASER~\cite{liu2025teaser} & 28 & 3.6 \\
        MD~\cite{hussen2020modality} & 33 & 126.0 \\
        \textbf{FAVOR} & \textbf{37} & \textbf{126.0} \\
        SHeaP~\cite{schoneveld2025sheap} & 420 & 87.0 \\
        FOCUS~\cite{li2023robust} & 230 & 25.6 \\
        OFER~\cite{selvaraju2025ofer} & 24000 & 633.7 \\
        \bottomrule
    \end{tabular}
\end{table}

\section{Additional Qualitative Results}
\label{sec:additional_qual}

\begin{figure*}[t!]
    \centering
    \begin{subfigure}[t]{\textwidth}
        \centering
        \includegraphics[width=\textwidth]{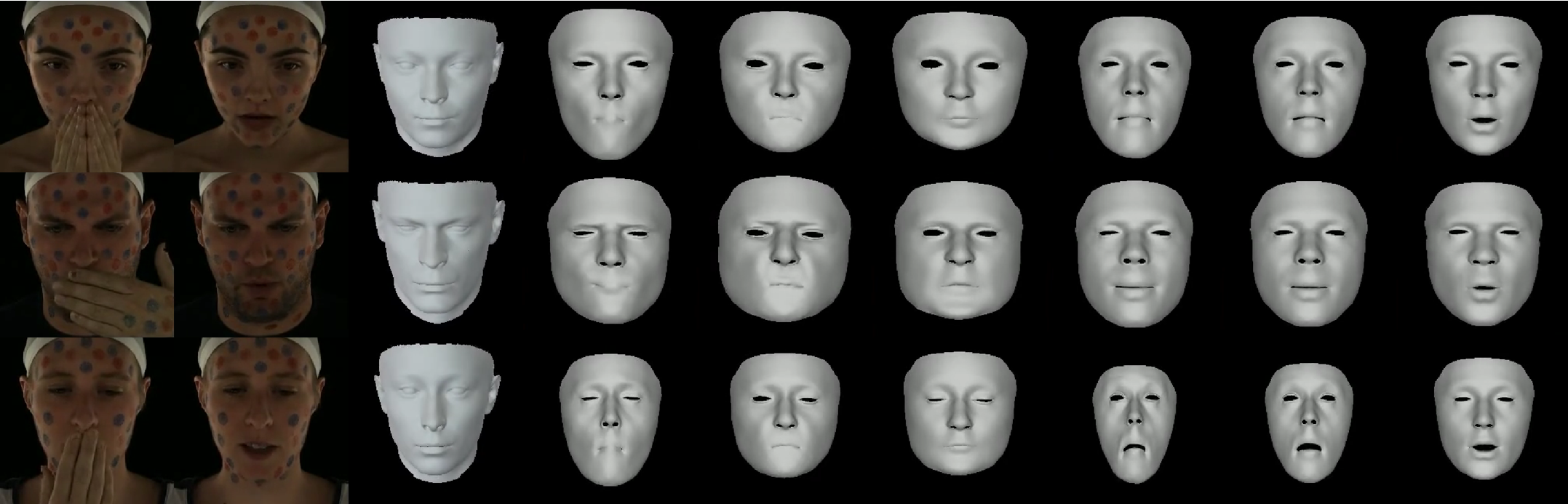}
        \caption{Results on VOCASET-occl which contains realistic occlusions. From left to right: synthetic occluded input, non-occluded input (for reference), Focus~\cite{li2023robust}, SMIRK~\cite{retsinas2024smirk}, TEASER~\cite{liu2025teaser}, SHeaP~\cite{schoneveld2025sheap}, MD-V~\cite{hussen2020modality}, MD~\cite{hussen2020modality}, FAVOR.}
        \label{fig:qual_vocaset}
    \vspace{5mm}
    \end{subfigure}
    \begin{subfigure}[t]{\textwidth}
        \centering
        \includegraphics[width=0.9\textwidth]{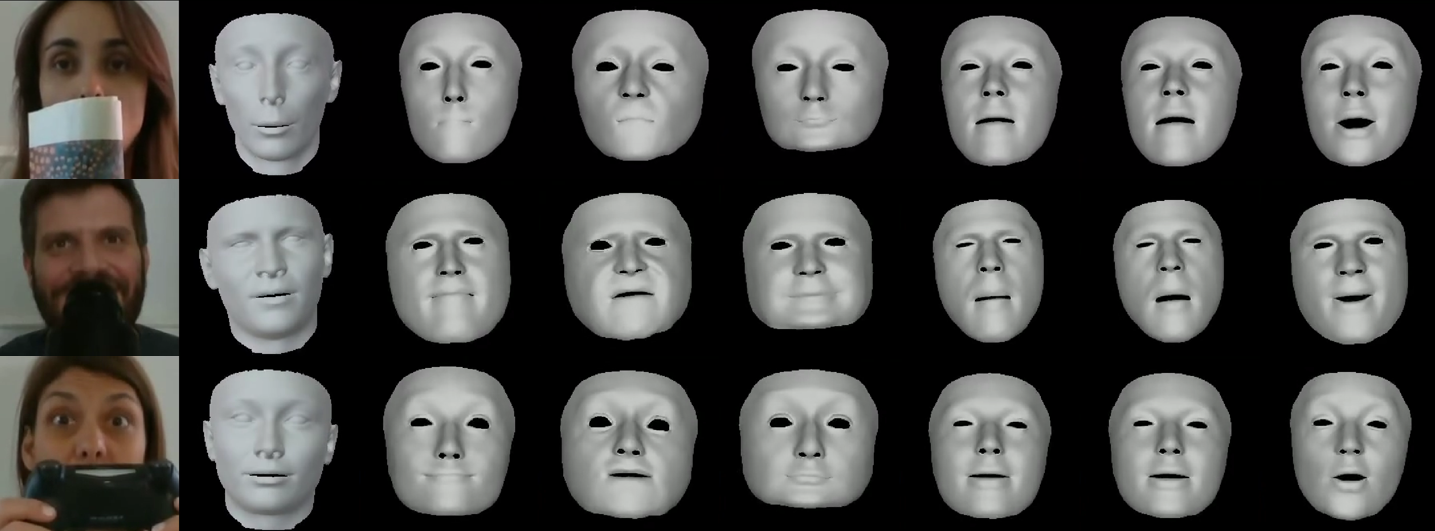}
        \includegraphics[width=0.9\textwidth]{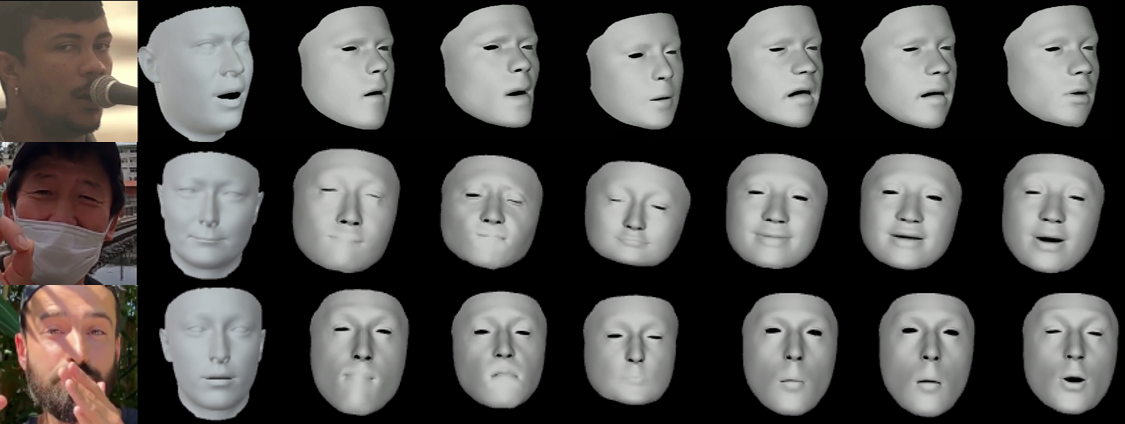}
        \caption{Up: FAVOR-bench. Down: CelebV-Text~\cite{yu2023celebv}. Real-world occluded sequences. Columns follow the same order as (a).}
        \label{fig:qual_celeb}
    \end{subfigure}
    \caption{Qualitative comparisons under occlusion.}
    \label{fig:qualitative}
\end{figure*}

We provide additional qualitative comparisons on VOCASET-occl, FAVOR-bench and CelebV-Text datasets in Figure~\ref{fig:qualitative}. VOCASET-occl contains realistic synthetic occlusions, while FAVOR-bench and CelebV-Text contains real physical occlusions. As shown, our method produces robust facial reconstructions with faithful articulation, while most competing methods introduce visible artifacts.

\section{Limitations and Failure Cases}
\label{sec:limitations}
Despite its strong performance, FAVOR has some limitations. First, the neural image-to-image translator, adopted from SMIRK and kept frozen during training, was primarily trained on unoccluded facial images. As a result, when the input contains heavily occluded faces, the quality of the final output may degrade. Second, the expression encoder relies on MobileNet for visual feature extraction, which, while computationally efficient, may limit the richness of the learned representations. FAVOR is also currently evaluated under relatively clean audio conditions and its robustness to noisy audio inputs has not been systematically studied. Finally, in scenarios where the face is occluded and the audio corresponds to an off-screen individual, the framework may produce mouth articulation that corresponds to the background individual.





\section{Social Impact and Ethical Considerations}
\label{sec:ethics}

Beyond its technical contributions, this work carries broader ethical implications. Robust 4D face reconstruction can benefit applications such as AR/VR, assistive technologies, and human-computer interaction. However, the ability to generate realistic facial reconstructions raises concerns around privacy and misinformation, as such technology could be misused to produce manipulated content without individuals' consent. We believe progress in this area must be guided by responsibility and transparency, and we will release our code and models for research purposes.

\bibliographystyle{ieeenat_fullname}
\bibliography{main}